\documentclass[10pt,twocolumn,letterpaper]{article}

\usepackage[pagenumbers]{cvpr}      %

\usepackage{cuted} %

\usepackage{currfile} %

\usepackage{caption} %

\usepackage{colortbl}

\usepackage{multirow}

\usepackage{xcolor}

\definecolor{checkgreen}{RGB}{46,139,87}
\definecolor{crossred}{RGB}{190,60,60}
\newcommand{\yesmark}{\textcolor{checkgreen}{\checkmark}}
\newcommand{\nomark}{\textcolor{crossred}{\(\times\)}}

\usepackage{pifont}
\usepackage{graphicx}
\usepackage{booktabs}

\usepackage{array}

\definecolor{cvprblue}{rgb}{0.21,0.49,0.74}
\usepackage[breaklinks,colorlinks,allcolors=cvprblue]{hyperref}

\title{StreamEmo: A Benchmark for Multimodal Streaming Emotion Understanding}

\author{%
  \textbf{Haoteng Gu}\thanks{Equal contribution.}\quad
  \textbf{Zhaoyan Pan}\footnotemark[1]\quad
  \textbf{Xiangdong Li}\footnotemark[1]\quad
  \textbf{Wenbo Hu}\quad
  \textbf{Luanbo Wan}\quad
  \textbf{Wei Zhang}\thanks{Corresponding author.}\\[5pt]
  Zhejiang University
}
\begin{document}
\maketitle
\begin{strip}
    \centering
    \includegraphics[width=\linewidth]{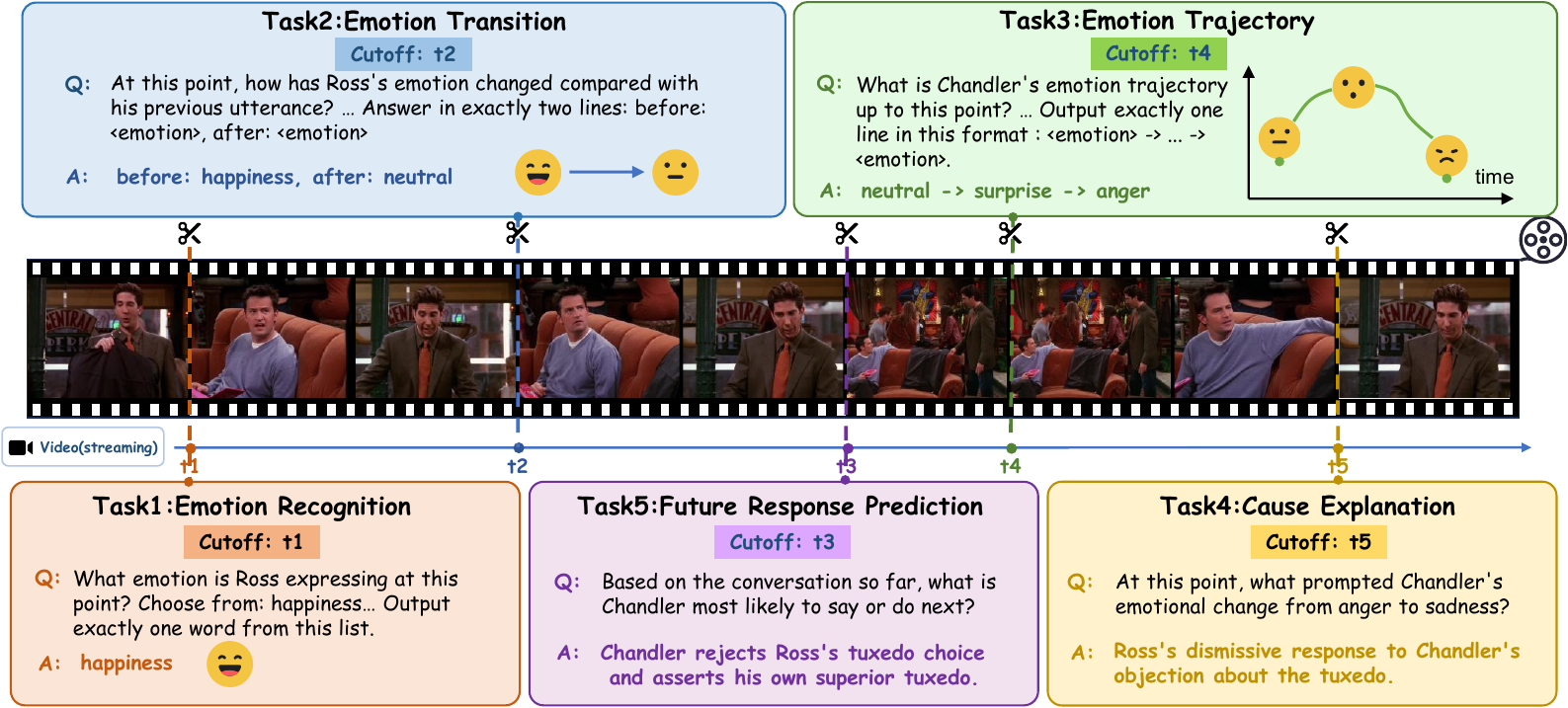}

    \captionsetup{hypcap=false}
    \captionof{figure}{
\textbf{Overview of StreamEmo tasks:} Emotion Recognition,
Emotion Transition, Emotion Trajectory, Cause Explanation,
and Future Response Prediction.
}
    \captionsetup{hypcap=true}

    \label{fig:streamemo_overview}
\end{strip}

\begin{abstract}
Understanding human emotions requires leveraging historical context and continuously updating emotional interpretations as new observations arrive. However, existing multimodal emotion benchmarks predominantly focus on short video clips and typically adopt offline settings, where complete video segments are available before inference. These settings do not adequately assess models' ability to leverage historical context and track emotional changes as multimodal information progressively unfolds. To address these gaps, we introduce: (1) \textbf{StreamEmo dataset}, the largest multimodal streaming emotion understanding dataset to date, built upon six existing datasets and comprising 131,830 question-answer pairs; (2) \textbf{StreamEmo benchmark}, which encompasses five task categories (emotion recognition, emotion transition, emotion trajectory, cause explanation, and future response prediction), extending emotion evaluation from the recognition of local emotional states to continuous understanding, dynamic tracking, and anticipation of subsequent developments in streaming scenarios; (3) \textbf{MSEmo}, a multimodal streaming emotion understanding model comprising two core modules: \textbf{AU-ViT}, which compresses visual inputs using temporal information from facial action units; and the \textbf{Speaker-State Memory Adapter (SSMA)}, which models speaker states and retrieves historical information to support streaming emotion understanding and prediction. Experiments show that streaming emotion understanding remains challenging for existing models, while MSEmo achieves state-of-the-art overall performance on StreamEmo.
\end{abstract}
    
\section{Introduction}
\label{sec:intro}

Human emotions are expressed through multiple modalities, including verbal content, vocal intonation, and facial expressions, which provide complementary emotional cues for emotion understanding.
Traditional multimodal emotion recognition methods primarily focus on extracting and fusing features to classify predefined emotion categories or sentiment polarities~\cite{cmn,mult}.
Recently, multimodal large language models (MLLMs) have integrated multimodal perception with natural language generation, extending emotion understanding beyond classification to describing emotional states and explaining their underlying causes~\cite{emotionllama,affectgpt}.

However, existing multimodal emotion evaluations mostly use short video clips as input, which generally provide limited context~\cite{mmeemotion,emotrans}.
In ongoing interactions, a person's emotional state may persist or change in response to preceding events and other participants' behaviors.
Evaluations based on isolated clips therefore provide limited insight into whether models can use longer histories to understand current emotions, track their evolution, and explain their causes.

Another limitation of many video-based evaluation settings is their reliance on offline inference, where the complete video is available before the model answers a question~\cite{videomme,mvbench}.
Under this setting, models can retrospectively access information from the entire interaction, which may include events occurring after the moment being evaluated.
In scenarios such as real-time video customer service and online education, systems need to understand current emotions as information arrives, track emotional changes, and identify early cues to subsequent emotional and behavioral developments.
This motivates a streaming evaluation setting that restricts models to information observed up to each evaluation point.

To address the limitations of existing evaluations in historical context and streaming input, we introduce StreamEmo for multimodal streaming emotion understanding.
We integrate emotion data from multiple sources to construct a dataset covering diverse individuals and interaction settings, providing a foundation for modeling emotional history and evaluating streaming emotion understanding.
Based on this dataset, we evaluate models at different points during interactions, assessing their ability to use observed information to understand current emotions, track emotional changes, and predict subsequent responses.
Our main contributions are summarized as follows.

\begin{figure}[t]
    \centering
    \includegraphics[width=\columnwidth]{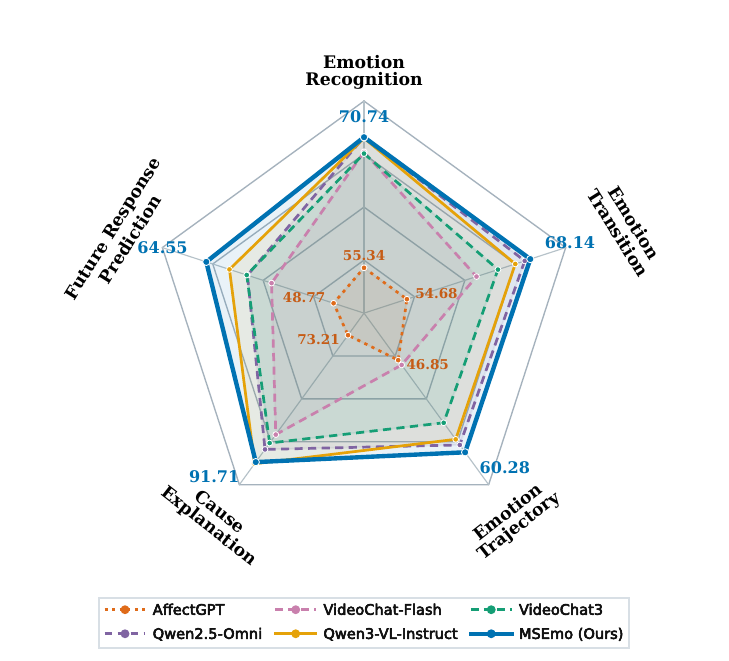}
    \caption{
    Comparison of fine-tuned models across the five StreamEmo tasks.
    }
    \label{fig:task_radar}
\end{figure}

\begin{itemize}
    \item We construct the \textbf{StreamEmo dataset} from six existing sources, covering English and Chinese across diverse settings, including individual expression, dyadic dialogue, and multiparty interaction.
    We organize individuals' emotion trajectories and use a relational hypergraph to connect events in dialogues, constructing diverse question-answer pairs for streaming emotion understanding.

    \item We design the \textbf{StreamEmo benchmark}, which comprises five task categories: emotion recognition, emotion transition, emotion trajectory, cause explanation, and future response prediction (Fig.~\ref{fig:streamemo_overview}).
    The benchmark requires models to answer questions based on the multimodal information observed up to each cutoff, with evaluation methods tailored to different task types.

    \item We propose \textbf{MSEmo}, a streaming-oriented multimodal emotion understanding model with two core modules.
    \textbf{AU-ViT} uses temporal information from facial action units to compress visual input, reducing redundancy while retaining emotion-related cues.
    The \textbf{Speaker-State Memory Adapter (SSMA)} maintains speaker-specific and global dialogue states and retrieves historical information relevant to the current question.
    As shown in Fig.~\ref{fig:task_radar}, MSEmo achieves
competitive performance across the five tasks and
state-of-the-art (SOTA) overall performance on StreamEmo.
\end{itemize}

\section{Related Work}
\label{sec:related_work}

\subsection{Multimodal emotion understanding}
\label{sec:related_emotion}

Traditional multimodal emotion recognition identifies emotion categories by fusing linguistic, acoustic, and visual information~\cite{cmn,mult}.
With the development of multimodal large language models (MLLMs), emotion understanding has expanded from category recognition to natural-language description and reasoning.
Emotion-LLaMA~\cite{emotionllama} explores multimodal emotion recognition and reasoning, while AffectGPT~\cite{affectgpt} uses emotion descriptions for richer understanding.
For evaluation, MME-Emotion~\cite{mmeemotion} and EmoBench-M~\cite{emobenchm} assess emotion understanding across diverse tasks and scenarios, while EmoTrans~\cite{emotrans} further evaluates emotion changes and next-emotion prediction.

However, many existing evaluations rely on short video clips with limited historical context, making it difficult to assess models' ability to understand emotions and their changes in light of past interactions.
In contrast, \textbf{StreamEmo} extends emotion evaluation to longer multimodal interaction histories, focusing on current emotions and their evolution.

\begin{figure}[t]
    \centering

    \begin{minipage}[c][4.2cm][c]{0.64\columnwidth}
        \centering
        \includegraphics[width=\linewidth]
            {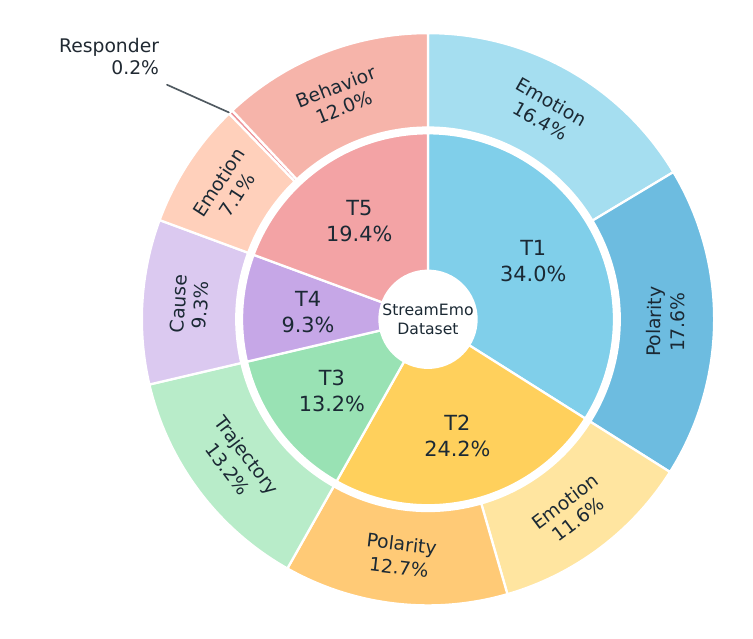}
    \end{minipage}%
    \hfill
    \begin{minipage}[c][4.2cm][c]{0.34\columnwidth}
        \centering
        \scriptsize
        \setlength{\tabcolsep}{3pt}
        \renewcommand{\arraystretch}{1.15}
        \begin{tabular}{cc}
            \toprule
            \textbf{Metric} & \textbf{Value} \\
            \midrule
            Sources    & 6 \\
            Languages  & EN / ZH \\
            Hours      & 132.41 \\
            Scenes     & 5,481 \\
            Segments   & 75,993 \\
            Tasks      & 5 \\
            QA pairs   & 131,830 \\
            Train QA   & 106,231 \\
            Val. QA    & 15,581 \\
            Test QA    & 10,018 \\
            \bottomrule
        \end{tabular}
    \end{minipage}

    \begin{minipage}[t]{0.64\columnwidth}
        \centering
        \caption{Task distribution.}
        \label{fig:task_distribution}
    \end{minipage}%
    \hfill
    \begin{minipage}[t]{0.34\columnwidth}
        \centering
        \captionof{table}{Statistics.}
        \label{tab:dataset_statistics}
    \end{minipage}
\end{figure}

\subsection{Streaming video understanding}
\label{sec:related_streaming}

Streaming video understanding has attracted increasing attention with the development of MLLMs, with research addressing information retention, inference efficiency, and online interaction under continuous inputs.
Zhang \etal~\cite{flashvstream} propose Flash-VStream to maintain video memory through context compression and detail retrieval, while StreamingVLM~\cite{streamingvlm} uses a compact KV cache to support continuous video processing.
For interaction, Qian \etal~\cite{dispider} introduce Dispider, which decouples perception, decision, and response to enable proactive online interaction.
For evaluation, OVBench~\cite{ovbench} and StreamingBench~\cite{streamingbench} assess perception, memory, and reasoning as information progressively arrives.

In streaming emotion understanding, TRACE~\cite{trace} focuses on the reliability of emotion recognition under partial observations, but its StreamMER dataset is drawn from a single television series, and its evaluation primarily targets emotion classification.
EmoS~\cite{emos} introduces a streaming subset of 50 continuous monologues for emotion annotation and analysis of emotional evolution, but the streaming data remain small in scale and cover a limited range of interaction settings.
To address these limitations, \textbf{StreamEmo} provides a large-scale streaming evaluation across diverse interaction settings, covering emotion recognition, emotion transition, emotion trajectory, cause explanation, and future response prediction.

\section{StreamEmo Dataset}
\label{sec:dataset}

\begin{figure*}[t]
    \centering
    \includegraphics[width=\textwidth]{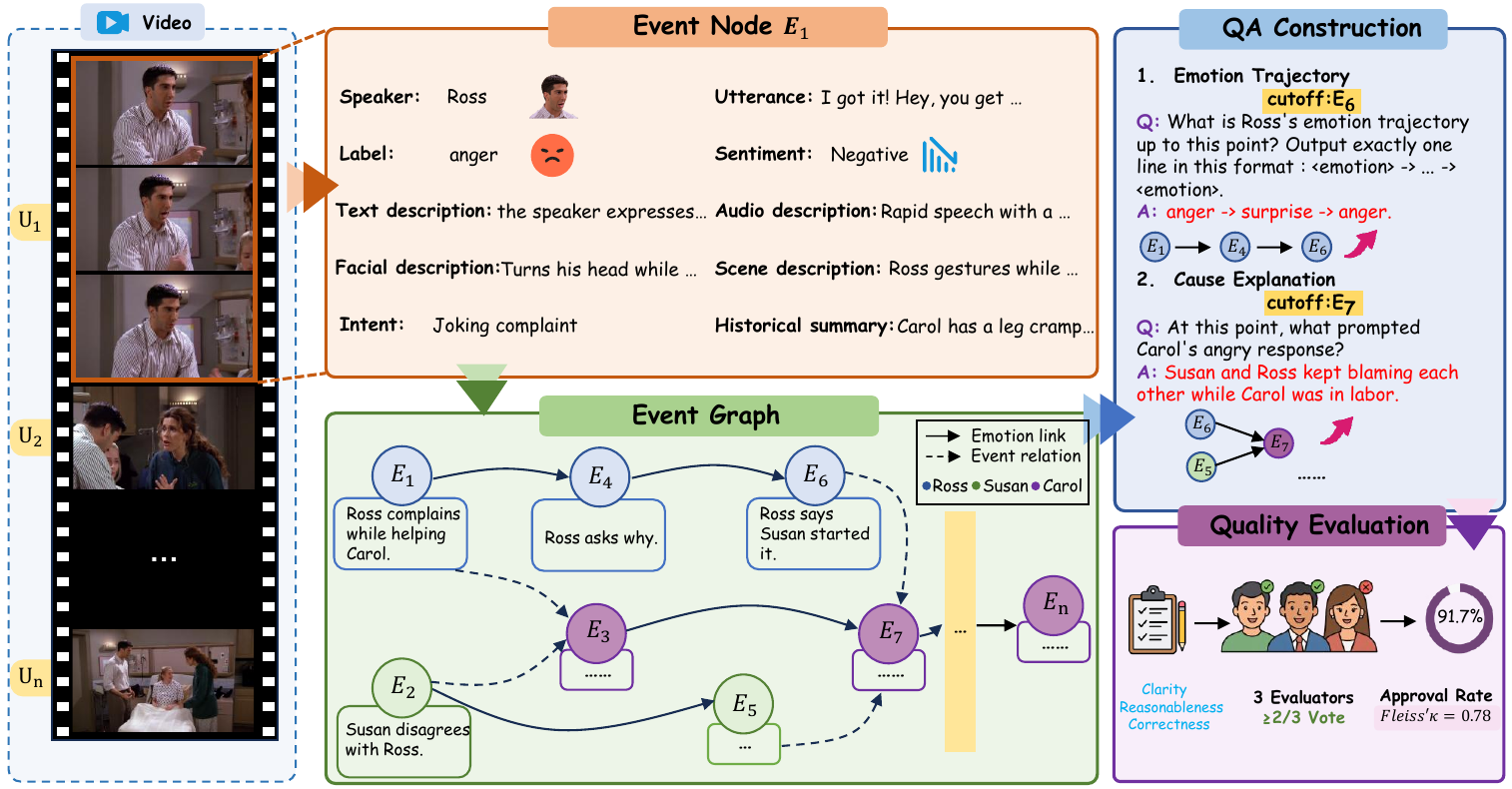}
    \caption{
\textbf{StreamEmo dataset construction.}
Segments are organized into event nodes and connected through emotion trajectories and event relations to support streaming emotion question-answer construction and quality assessment.
}
    \label{fig:data_construction}
\end{figure*}

\subsection{Dataset Overview}
\label{sec:dataset_overview}

The StreamEmo dataset is built upon six existing multimodal emotion datasets: IEMOCAP~\cite{iemocap}, MELD~\cite{meld}, CMU-MOSI~\cite{mosi}, CMU-MOSEI~\cite{mosei}, MultiDialog~\cite{multidialog}, and EmotionTalk~\cite{emotiontalk}.
It covers English and Chinese across diverse settings, including individual expression, dyadic dialogue, and multiparty interaction.
The task distribution and dataset statistics are shown in Fig.~\ref{fig:task_distribution} and Table~\ref{tab:dataset_statistics}, respectively.
We organize dialogues and videos into temporally ordered utterance-level segments with available multimodal information.
All question-answer pairs associated with the same scene are assigned to the same split.
Details of the source datasets, preprocessing, and data splits are provided in Appendix~A.
Table~\ref{tab:benchmark_comparison} compares StreamEmo with existing multimodal emotion understanding benchmarks.

\begin{table}[t]
    \centering
    \caption{
    \textbf{Comparison with emotion understanding benchmarks.}
    Hrs. and Avg denote total duration in hours and average duration per video in seconds, respectively.
    Str. indicates streaming input; Temp., Cau., and Fut. indicate emotion transition or trajectory, cause explanation, and future response prediction, respectively.
    MME-Emo, EmoB-M, LongEmo, and VQAU denote MME-Emotion, EmoBench-M, LongEmoBench, and VQAU-Bench, respectively.
    }
    \label{tab:benchmark_comparison}

    \definecolor{checkgreen}{RGB}{46,139,87}
\definecolor{crossred}{RGB}{190,60,60}
\def\yesmark{\textcolor{checkgreen}{\scalebox{1.1}{\ding{51}}}}
\def\nomark{\textcolor{crossred}{\scalebox{1.1}{\ding{55}}}}

    \setlength{\tabcolsep}{2pt}
    \resizebox{\columnwidth}{!}{
    \begin{tabular}{lcccccccc}
        \toprule
        \textbf{Benchmark} & \textbf{\#Vid} & \textbf{Hrs.}
        & \textbf{Avg} & \textbf{\#QA} & \textbf{Str.}
        & \textbf{Temp.} & \textbf{Cau.} & \textbf{Fut.} \\
        \midrule

        OV-MER~\cite{ovmer}
        & 332 & 0.37 & 3.99 & 332
        & \nomark & \nomark & \nomark & \nomark \\

        SMILE~\cite{smile}
        & 887 & 6.78 & 27.50 & 887
        & \nomark & \nomark & \yesmark & \nomark \\

        MTMEUR~\cite{mtmeur}
        & 1,451 & 6.80 & 16.87 & 5.1K
        & \nomark & \yesmark & \yesmark & \yesmark \\

        MME-Emo~\cite{mmeemotion}
        & 6,500 & 8.60 & 4.76 & 6.5K
        & \nomark & \nomark & \nomark & \nomark \\

        EmoB-M~\cite{emobenchm}
        & 5,642 & 11.90 & 7.59 & 5.6K
        & \nomark & \nomark & \yesmark & \nomark \\

        LongEmo~\cite{longemobench}
        & 1,354 & 69.80 & 185.58 & 2.0K
        & \nomark & \yesmark & \yesmark & \nomark \\

        VQAU~\cite{vqaubench}
        & 2,976 & 242.39 & 293.21 & 48.9K
        & \nomark & \nomark & \yesmark & \nomark \\

        \midrule
        \textbf{StreamEmo}
        & \textbf{5,481} & \textbf{132.41} & \textbf{86.97}
        & \textbf{131.8K}
        & \yesmark & \yesmark & \yesmark & \yesmark \\
        \bottomrule
    \end{tabular}
    }
\end{table}

\subsection{Data Annotation}
\label{sec:data_annotation}

The overall dataset construction pipeline is illustrated in Fig.~\ref{fig:data_construction}. We adopt a model-driven annotation pipeline to generate
textual, acoustic, facial, and scene descriptions for each
segment. We use Qwen3.6-35B-A3B-FP8~\cite{qwen36} primarily
for textual and visual descriptions, and SALMONN~\cite{salmonn}
for acoustic descriptions. We detect faces using YuNet~\cite{yunet}, verify their identities using speaker information, and generate facial expression descriptions.
Scene descriptions capture the environment, actions, and
interactions.

Beyond these multimodal descriptions, we summarize preceding interactions for each segment and infer its communicative intent from its content and dialogue history.
The summary provides historical context for question-answer construction, while the intent helps establish relations between events.

We organize each segment as an event node associated with its speaker, timestamp, transcript, and available multimodal descriptions.
Using the emotion or sentiment polarity labels provided by the source datasets, we connect the states of consecutive segments by the same speaker in chronological order to form individual emotion trajectories.

To establish relationships between the current event and historical events, we construct an event relation hypergraph.
For each current event, we retain the most recent historical events and use Qwen to assess and rank earlier events to form a candidate history set \(\mathcal{C}_i\).

For the current event \(e_i\), Qwen selects one to three relevant historical events from \(\mathcal{C}_i\) and describes their relationship with \(e_i\) as \(r_i\).
Let \(\mathcal{S}_i\) denote the selected events.
The resulting relation hyperedge is represented as
\begin{equation}
h_i=(\mathcal{S}_i,e_i,r_i),\quad
\mathcal{S}_i\subseteq\mathcal{C}_i,\quad
1\leq|\mathcal{S}_i|\leq 3.
\label{eq:relation_hyperedge}
\end{equation}

\subsection{Question-Answer Construction}
\label{sec:qa_construction}

Using the annotations above and the information available in each source dataset, we construct streaming emotion question-answer pairs across five task categories.
Models answer each question using only information observed up to its cutoff.

\noindent\textbf{Emotion Recognition.}
We use emotion or sentiment polarity labels from the source datasets to construct questions about the target person's current state.

\noindent\textbf{Emotion Transition.}
We use a large language model and the emotion or sentiment polarity labels from the source datasets to construct questions that compare the same person's states at two different points.

\noindent\textbf{Emotion Trajectory.}
We use the target person's emotion trajectory up to the current observation cutoff and merge consecutive identical labels to form an emotion sequence for constructing trajectory questions.

\noindent\textbf{Cause Explanation.}
We identify emotion changes using the speaker's emotion trajectory and retrieve related historical events and their relation descriptions from the event relation hypergraph to generate cause explanation question-answer pairs.

\noindent\textbf{Future Response Prediction.}
We construct three types of prediction questions concerning the emotion, behavior, and responder of a subsequent response.
The reference answers are determined using the emotion label, actual behavior, and speaker of the subsequent segment, respectively.

\subsection{Quality Assessment}
\label{sec:quality_control}

We check the generated communicative intents against the dialogue history and current segment. For event relations, we verify event identities, temporal order, evidence availability, and consistency with the dialogue.

For future response prediction, we check whether the observed history supports the reference emotion and provides a reasonable basis for predicting the subsequent behavior. We also check the predicted behavior and responder against the subsequent interaction.

To evaluate the quality of the automatically constructed question-answer pairs, we conduct stratified random sampling across task categories and data sources. Three trained human evaluators independently assess each sampled question-answer pair for question clarity and reasonableness and answer correctness. A pair is considered valid if at least two evaluators judge it to be acceptable. The human approval rate of the sampled pairs is 91.7\%. We also compute Fleiss' Kappa~\cite{fleiss1971} from the evaluators' independent judgments to measure inter-annotator agreement, obtaining a score of 0.78.
Details of event selection, relation annotation, and quality assessment are provided in Appendix~B.

\section{StreamEmo Benchmark}
\label{sec:benchmark}

The StreamEmo benchmark evaluates multimodal emotion understanding in streaming scenarios across five task categories, using metrics suited to each task's output format.

\noindent\textbf{Emotion Recognition.}
This task requires models to identify the target person's current emotion or sentiment polarity.
We evaluate both using macro-averaged F1 and report their average as the task score.

\noindent\textbf{Emotion Transition.}
This task requires models to compare the target person's emotional states or sentiment polarities at two specified points.
We use Pair Accuracy (PA), which requires both states to be correctly identified:
\begin{equation}
\mathrm{PA}
=
\frac{1}{N}\sum_{i=1}^{N}
\mathbf{1}\!\left[
\hat{y}_{i}^{b}=y_{i}^{b}
\;\land\;
\hat{y}_{i}^{a}=y_{i}^{a}
\right],
\label{eq:pair_accuracy}
\end{equation}
where \(N\) is the number of samples, \(y\) and \(\hat{y}\) are the reference and predicted labels, and \(b\) and \(a\) denote the earlier and current points, respectively.
The task score is the average PA for emotion and sentiment polarity transitions.

\noindent\textbf{Emotion Trajectory.}
This task requires models to provide the target person's emotion sequence in chronological order up to the observation cutoff.
We evaluate the predicted sequence using a similarity score based on Levenshtein edit distance~\cite{levenshtein1966}:
\begin{equation}
S_{\mathrm{traj}}
=
1-\frac{d(\hat{T},T)}{\max(|\hat{T}|,|T|)},
\label{eq:trajectory_score}
\end{equation}
where \(T\) and \(\hat{T}\) are the reference and predicted emotion sequences, and \(d\) is the minimum number of label insertions, deletions, and substitutions needed to transform \(\hat{T}\) into \(T\).
The task score is the average similarity across all samples.

\noindent\textbf{Cause Explanation.}
This task requires models to explain the cause of the target person's emotion change using the observed history.
We use Qwen3.6-35B-A3B-FP8~\cite{qwen36} as an LLM judge~\cite{zheng2023judge} to score each answer from 0 to 3 based on the question, visible dialogue history, and reference answer.
The score reflects whether the answer correctly identifies the key cause and its connection to the emotion change.
We normalize the scores to \([0,1]\) and average them across samples.

\noindent\textbf{Future Response Prediction.}
This task requires models to predict the emotion, behavior, or responder of a subsequent response based on the observed information.
We use macro-averaged F1 for emotion prediction and accuracy for responder prediction.
For behavior prediction, we use Qwen3.6-35B-A3B-FP8 as an LLM judge to score the generated answers and normalize the scores to \([0,1]\).
The task score is the equally weighted average of the three prediction scores.

Finally, we compute the overall score as the equally weighted average of the scores across the five task categories.
Further details of the evaluation metrics and scoring criteria are provided in Appendix~C.

\section{MSEmo}
\label{sec:msemo}

\begin{figure*}[t]
    \centering
    \includegraphics[width=\textwidth]{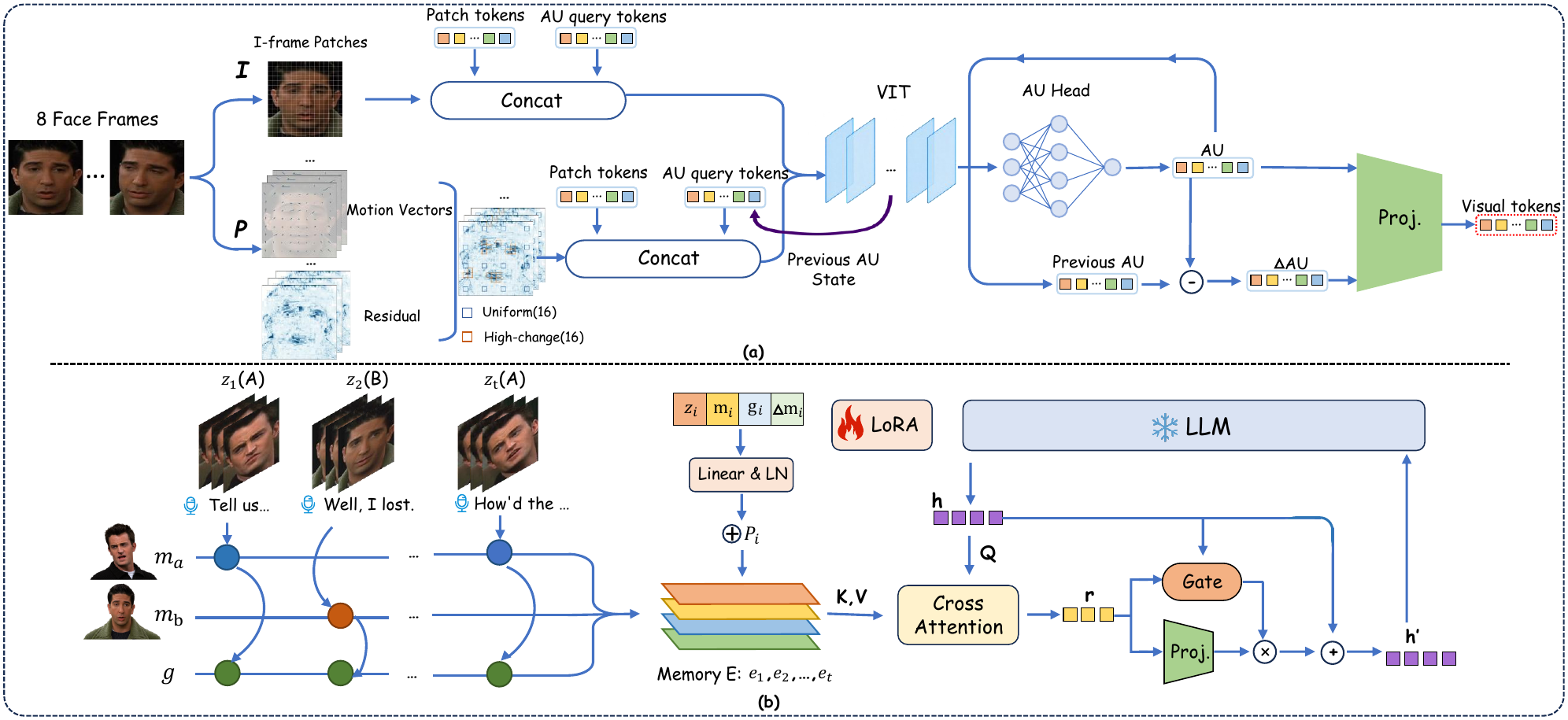}
    \caption{
    \textbf{Overview of MSEmo.}
    (a) AU-ViT compresses facial frames into visual tokens.
    (b) SSMA maintains speaker and dialogue states and retrieves historical information.
    }
    \label{fig:msemo_framework}
\end{figure*}

\subsection{Overview}
\label{sec:msemo_overview}

As illustrated in Fig.~\ref{fig:msemo_framework}, MSEmo uses Qwen2.5-Omni~\cite{qwen25omni} as its multimodal backbone to answer emotion-related questions based on the observed dialogue.
Given an observation cutoff, we represent the visible dialogue history as a sequence of segments in chronological order:
\begin{equation}
\mathcal{D}_{t}=(u_{1},u_{2},\ldots,u_{t}),
\quad
u_{i}=(s_{i},x_{i}^{T},x_{i}^{A},x_{i}^{V}),
\label{eq:dialogue_input}
\end{equation}
where \(u_i\) denotes the \(i\)-th segment, \(t\) is the segment position corresponding to the observation cutoff, and \(s_i\) is its speaker.
The variables \(x_i^T\), \(x_i^A\), and \(x_i^V\) denote its text, audio, and facial visual inputs, respectively.
Given a question \(q\), MSEmo generates an answer based on the visible history \(\mathcal{D}_t\).

To reduce visual redundancy, we design AU-ViT to compress each segment's facial frame sequence into visual tokens.
We further introduce the Speaker-State Memory Adapter (SSMA), which sequentially updates speaker-specific and global dialogue states and retrieves historical information based on the model's hidden states to support answer generation.

\subsection{AU-ViT}
\label{sec:au_vit}

As video input accumulates, similar adjacent facial frames produce many redundant visual tokens.
To reduce this redundancy, we design AU-ViT to generate compact facial representations by modeling inter-frame changes.

For each segment, we sample eight facial frames in chronological order and encode them as one I-frame followed by seven P-frames.
The I-frame provides full facial information to initialize the facial action unit (AU) states.
For each P-frame, AU-ViT uses motion vectors and motion-compensated residuals to sequentially update these states.
The AU states at each time step are mapped to a visual token.

For each P-frame, we extract motion vectors from the encoded sequence and compute the motion-compensated residual:
\begin{equation}
R_k = X_k - \mathrm{Warp}(X_{k-1}, M_k),
\quad k = 2,\ldots,8,
\label{eq:motion_residual}
\end{equation}
where \(X_k\) and \(X_{k-1}\) are the normalized current and preceding frames, \(M_k\) denotes the motion vectors of frame \(k\), and \(\mathrm{Warp}\) performs motion compensation on the preceding frame using \(M_k\).
We combine \(R_k\) and \(M_k\) to represent inter-frame changes.

We divide the change representation into a \(16 \times 16\) grid of patches and select 32 patches for encoding.
Among them, 16 are uniformly distributed to cover the face, while the other 16 are selected from the remaining patches based on the combined magnitude of their residuals and motion vectors.

To model facial actions, we introduce 17 learnable AU queries, each corresponding to a facial action unit, such as brow lowering or lip corner pulling. These queries are fed into the visual encoder~\cite{vit} together with the image patches to obtain a state representation for each AU.

For the I-frame, the visual encoder generates the initial AU states from the full facial image patches and AU queries.
For each subsequent P-frame, the model updates the AU states using the selected change patches and the previous AU states:
\begin{equation}
H_{1} = \mathrm{ViT}_{\mathrm{AU}}(P_{1}, Q),
\label{eq:au_initial}
\end{equation}
\begin{equation}
H_{k} = \mathrm{ViT}_{\mathrm{AU}}(P_{k}, Q + H_{k-1}),
\quad k = 2,\ldots,8,
\label{eq:au_update}
\end{equation}
where \(Q\) denotes the 17 learnable AU queries and \(H_k\) denotes the AU states at frame \(k\).
\(P_1\) denotes the full patch representations of the I-frame, and \(P_k\) denotes the selected change patch representations of frame \(k\), for \(k=2,\ldots,8\).
\(\mathrm{ViT}_{\mathrm{AU}}\) denotes the visual encoder and returns the outputs corresponding to the AU queries.

For each frame, we use a shared neural network to map the 17 AU states to their corresponding AU intensities:
\begin{equation}
a_k = \sigma\bigl(g(H_k)\bigr),
\label{eq:au_intensity}
\end{equation}
where \(g\) denotes the shared neural network, \(\sigma\) is the sigmoid function, and \(a_k\) contains the 17 AU intensities predicted for frame \(k\).
We train AU-ViT using AU intensity pseudo-labels generated by OpenFace~\cite{openface}.
AU definitions and training details are provided in Appendix~D.

\begin{table*}[t]
    \centering
    \caption{
\textbf{Main results on StreamEmo.}
Gray and unshaded rows indicate fine-tuned and zero-shot results, respectively.
A, V, and T denote audio, visual, and text inputs; E, S, R, and B denote emotion, sentiment polarity, responder, and behavior, respectively.
Overall is the average of the five task scores.
}
    \label{tab:main_results}

    \setlength{\tabcolsep}{2.5pt}
    \resizebox{\textwidth}{!}{
    \begin{tabular}{lccc ccc ccc c c cccc c}
        \toprule

        \multicolumn{1}{c}{\multirow{2}{*}{\textbf{Model}}}
        & \multicolumn{3}{c}{\textbf{Modality}}
        & \multicolumn{3}{c}{\textbf{T1: Recognition}}
        & \multicolumn{3}{c}{\textbf{T2: Transition}}
        & \textbf{T3}
        & \textbf{T4}
        & \multicolumn{4}{c}{\textbf{T5: Prediction}}
        & \multirow{2}{*}{\textbf{Overall}} \\

        \cmidrule(lr){2-4}
        \cmidrule(lr){5-7}
        \cmidrule(lr){8-10}
        \cmidrule(lr){13-16}

        & \textbf{A} & \textbf{V} & \textbf{T}
        & \textbf{E} & \textbf{S} & \textbf{Avg}
        & \textbf{E} & \textbf{S} & \textbf{Avg}
        & \textbf{Traj.}
        & \textbf{Cause}
        & \textbf{E} & \textbf{R} & \textbf{B} & \textbf{Avg}
        & \\
        \midrule

\multicolumn{17}{c}{\textit{General-purpose models}} \\

        Qwen2.5-Omni-3B~\cite{qwen25omni}
        & $\checkmark$ & $\checkmark$ & $\checkmark$
        & 29.06 & 78.63 & 53.85
        & 12.70 & 26.59 & 19.64
        & 22.60 & 41.54
        & 26.96 & 40.00 & 30.83 & 32.60
        & 34.04 \\

        \rowcolor{gray!12}
        Qwen2.5-Omni-3B~\cite{qwen25omni}
        & $\checkmark$ & $\checkmark$ & $\checkmark$
        & 54.73 & 84.60 & 69.66
        & 42.13 & 90.44 & 66.29
        & 58.25 & 87.28
        & 42.05 & 86.67 & 49.69 & 59.47
        & 68.19 \\

        Qwen2.5-Omni-7B~\cite{qwen25omni}
        & $\checkmark$ & $\checkmark$ & $\checkmark$
        & 35.44 & 81.28 & 58.36
        & 17.20 & 55.69 & 36.45
        & 14.38 & 71.66
        & 23.64 & 73.33 & \textbf{58.55} & 51.84
        & 46.54 \\

        \rowcolor{gray!12}
        Qwen2.5-Omni-7B~\cite{qwen25omni}
        & $\checkmark$ & $\checkmark$ & $\checkmark$
        & 55.79 & 85.72 & \textbf{70.76}
        & 44.71 & 90.36 & 67.53
        & 59.21 & 89.86
        & 39.45 & 86.67 & 52.24 & 59.45
        & 69.36 \\

        Qwen3-VL-8B-Instruct~\cite{qwen3vl}
        & $\times$ & $\checkmark$ & $\checkmark$
        & 36.63 & 75.18 & 55.91
        & 17.20 & 51.78 & 34.49
        & 24.00 & 73.50
        & 26.85 & 64.44 & 41.89 & 44.39
        & 46.46 \\

        \rowcolor{gray!12}
        Qwen3-VL-8B-Instruct~\cite{qwen3vl}
        & $\times$ & $\checkmark$ & $\checkmark$
        & \textbf{56.09} & 85.18 & 70.63
        & 43.33 & 89.66 & 66.50
        & 58.39 & \textbf{91.95}
        & 39.90 & \textbf{93.33} & 51.80 & 61.68
        & 69.83 \\
        \midrule

\multicolumn{17}{c}{\textit{Emotion-specialized models}} \\

        AffectGPT~\cite{affectgpt}
        & $\checkmark$ & $\checkmark$ & $\checkmark$
        & 31.17 & 75.45 & 53.31
        & 0.18 & 23.37 & 11.78
        & 19.06 & 23.08
        & 16.70 & 26.67 & 22.05 & 21.81
        & 25.81 \\

        \rowcolor{gray!12}
AffectGPT~\cite{affectgpt}
& $\checkmark$ & $\checkmark$ & $\checkmark$
& 38.42 & 72.26 & 55.34
& 32.38 & 76.98 & 54.68
& 46.85 & 73.21
& 31.28 & 73.33 & 41.70 & 48.77
& 55.77 \\

\multicolumn{17}{c}{\textit{Long-video models}} \\

        VideoChat-Flash-7B~\cite{videochatflash}
        & $\times$ & $\checkmark$ & $\checkmark$
        & 27.85 & 75.50 & 51.67
        & 15.82 & 72.46 & 44.14
        & 34.52 & 53.35
        & 20.25 & 48.89 & 43.95 & 37.70
        & 44.28 \\

        \rowcolor{gray!12}
        VideoChat-Flash-7B~\cite{videochatflash}
        & $\times$ & $\checkmark$ & $\checkmark$
        & 53.29 & 84.72 & 69.00
        & 35.05 & 89.49 & 62.27
        & 47.55 & 87.70
        & 37.10 & 82.22 & 50.06 & 56.46
        & 64.60 \\

        LongVU-Qwen2-7B~\cite{longvu}
        & $\times$ & $\checkmark$ & $\checkmark$
        & 22.18 & 52.29 & 37.24
        & 11.59 & 56.04 & 33.81
        & 25.54 & 48.26
        & 14.61 & 55.56 & 20.36 & 30.18
        & 35.00 \\

        \rowcolor{gray!12}
        LongVU-Qwen2-7B~\cite{longvu}
        & $\times$ & $\checkmark$ & $\checkmark$
        & 45.40 & 84.19 & 64.80
        & 27.97 & 85.14 & 56.56
        & 46.09 & 83.28
        & 31.66 & 82.22 & 46.36 & 53.41
        & 60.83 \\
        \midrule

\multicolumn{17}{c}{\textit{Streaming models}} \\

        VideoChat3-4B~\cite{videochat3}
        & $\times$ & $\checkmark$ & $\checkmark$
        & 34.58 & 78.28 & 56.43
        & 17.94 & 57.52 & 37.73
        & 16.15 & 62.29
        & 26.79 & 77.78 & 53.00 & 52.53
        & 45.02 \\

        \rowcolor{gray!12}
        VideoChat3-4B~\cite{videochat3}
        & $\times$ & $\checkmark$ & $\checkmark$
        & 53.42 & 84.21 & 68.81
        & 39.56 & 89.66 & 64.61
        & 55.98 & 88.93
        & 34.27 & \textbf{93.33}     & 51.02 & 59.54
        & 67.58 \\

        VideoChat-Online-4B~\cite{ovbench}
        & $\times$ & $\checkmark$ & $\checkmark$
        & 24.11 & 80.30 & 52.21
        & 16.84 & 55.17 & 36.00
        & 30.69 & 47.68
        & 17.57 & 84.44 & 32.97 & 44.99
        & 42.31 \\

        \rowcolor{gray!12}
VideoChat-Online-4B~\cite{ovbench}
& $\times$ & $\checkmark$ & $\checkmark$
& 46.12 & 81.36 & 63.74
& 37.26 & 84.62 & 60.94
& 53.26 & 82.55
& 37.44 & 80.00 & 49.99 & 55.81
& 63.26 \\

        \rowcolor{cyan!12}
\textbf{MSEmo (Ours)}
& $\checkmark$ & $\checkmark$ & $\checkmark$
& 55.36 & \textbf{86.12} & 70.74
& \textbf{44.80} & \textbf{91.49} & \textbf{68.14}
& \textbf{60.28} & 91.71
& \textbf{45.18} & 91.11 & 57.35 & \textbf{64.55}
& \textbf{71.08} \\

        \bottomrule
    \end{tabular}
    }
\end{table*}

To represent facial action changes over time, we map the current AU intensities, adjacent-frame intensity differences, and temporal information to a visual token:
\begin{equation}
v_k = \mathrm{Proj}\bigl(a_k, a_k-a_{k-1}, \Delta t_k, \tau_k\bigr),
\label{eq:au_token}
\end{equation}
where \(\mathrm{Proj}\) denotes the projection layer, \(\Delta t_k\) is the time interval between adjacent sampled frames, and \(\tau_k\) is the time elapsed since the first frame.
The intensity difference for the first frame is set to zero.
Through this process, the eight facial frames of each segment are converted into eight visual tokens in chronological order.

\subsection{Speaker-State Memory Adapter}
\label{sec:ssma}

In multiparty conversations, a person's emotion may depend on their previous state, other participants, and dialogue progression. To make use of this history, we introduce the Speaker-State Memory Adapter (SSMA), which maintains speaker-specific and global dialogue states and retrieves relevant historical information conditioned on the question.

For the \(i\)-th segment, we apply average pooling to the text, audio, and visual input representations and project them to a common dimension.
We then fuse them to obtain a multimodal segment representation \(z_i\).

For the \(i\)-th segment, two independent gated recurrent units (GRUs)~\cite{gru} sequentially update the current speaker state and the global dialogue state:
\begin{equation}
m_{s_i,i}
=
\mathrm{GRU}_{s}\bigl([z_i;g_{i-1}],m_{s_i,i-1}\bigr),
\label{eq:speaker_update}
\end{equation}
\begin{equation}
g_i
=
\mathrm{GRU}_{g}\bigl([z_i;m_{s_i,i}],g_{i-1}\bigr),
\label{eq:global_update}
\end{equation}
where \(m_{s_i,i-1}\) and \(g_{i-1}\) are the previous speaker and global states, and \([\,;\,]\) denotes vector concatenation.
For each segment, only the current speaker's state and the global state are updated.
All states are initialized to zero.

After each update, we construct a historical record:
\begin{equation}
\begin{aligned}
e_i = \mathrm{LN}\bigl(&\mathrm{Linear}_{e}(
[z_i;m_{s_i,i};g_i;\\
& m_{s_i,i}-m_{s_i,i-1}])\bigr)+p_i,
\end{aligned}
\label{eq:memory_record}
\end{equation}
where \(\mathrm{Linear}_{e}\) is a learnable linear mapping, \(\mathrm{LN}\) denotes layer normalization, and \(p_i\) is the segment position encoding.
The records of all observed segments form the memory \(E=[e_1,e_2,\ldots,e_t]\).

To retrieve historical information relevant to the current question, we use a language model hidden state \(h\) as a query:
\begin{equation}
r=\mathrm{Attention}(W_qh,W_kE,W_vE),
\label{eq:memory_read}
\end{equation}
where \(W_q\), \(W_k\), and \(W_v\) are learnable mappings for the query, keys, and values, and \(r\) is the retrieved historical representation.
We incorporate \(r\) into the hidden state through a gated residual connection:
\begin{equation}
h' = h + \sigma\bigl(\mathrm{Linear}_{m}([h;r])\bigr)W_{\mathrm{out}}r,
\label{eq:memory_fusion}
\end{equation}
where \(\mathrm{Linear}_{m}\) is a learnable linear mapping for computing the gate, \(\sigma\) is the sigmoid function, and \(W_{\mathrm{out}}\) maps \(r\) to the dimension of the language model hidden state.
The updated hidden state \(h'\) is used to generate the answer.

\section{Experiments}
\label{sec:experiments}

\noindent\textbf{Main Results.}
We fine-tune MSEmo using LoRA. Table~\ref{tab:main_results} presents the zero-shot and
fine-tuned results of different models on StreamEmo.
We evaluate four representative categories of models:
general-purpose multimodal models, emotion-specialized models,
long-video understanding models, and streaming video
understanding models.
Details of the baseline models and evaluation settings are provided in Appendix~E.
In the zero-shot setting, the general-purpose multimodal models Qwen2.5-Omni-7B~\cite{qwen25omni} and Qwen3-VL-8B-Instruct~\cite{qwen3vl} achieve relatively strong overall performance.
Long-video and streaming video understanding models also demonstrate emotion understanding capabilities on StreamEmo.
The emotion-specialized model AffectGPT~\cite{affectgpt} shows comparatively limited overall performance.
These results indicate that there is still room for improvement across streaming emotion understanding tasks.
In the fine-tuned setting, MSEmo achieves the best overall performance among the evaluated models.
Compared with the strongest evaluated baseline,
Qwen3-VL-8B-Instruct~\cite{qwen3vl}, MSEmo improves the overall score by
1.25 percentage points.
These results suggest that explicitly modeling speaker states and retrieving relevant historical information can benefit emotion understanding and response prediction in streaming interactions.

\paragraph{Component ablation.}
Table~\ref{tab:component_ablation} presents the component ablation results for MSEmo.
Removing SSMA reduces the overall score from 71.08 to 69.09, indicating that state memory benefits streaming emotion understanding.
Using only the speaker-specific state or the global dialogue state yields overall scores of 69.94 and 69.36, respectively.
The full model, which uses both states, achieves the highest score among these three configurations, suggesting that the two states provide complementary historical information.
Removing AU-ViT improves the overall score by only 0.05 points, indicating that the full model maintains comparable task performance with compressed visual inputs.
We further analyze the efficiency of AU-ViT below.

\begin{table}[t]
    \centering
    \caption{
\textbf{Component ablation of MSEmo.}
Speaker and Global denote speaker-specific and global states in SSMA, respectively.
}
    \label{tab:component_ablation}

    \setlength{\tabcolsep}{3pt}
    \resizebox{\columnwidth}{!}{
    \begin{tabular}{lccc cccccc}
        \toprule

        \textbf{Configuration}
        & \textbf{AU-ViT}
        & \textbf{Speaker}
        & \textbf{Global}
        & \textbf{T1}
        & \textbf{T2}
        & \textbf{T3}
        & \textbf{T4}
        & \textbf{T5}
        & \textbf{Overall} \\

        \midrule

        w/o AU-ViT
        & $\times$ & $\checkmark$ & $\checkmark$
        & \textbf{70.80} & \textbf{68.15} & 59.69
        & \textbf{91.73} & \textbf{65.29}
        & \textbf{71.13} \\

        w/o SSMA
        & $\checkmark$ & $\times$ & $\times$
        & 69.19 & 66.97 & 58.71
        & 89.84 & 60.73
        & 69.09 \\

        Speaker-only
        & $\checkmark$ & $\checkmark$ & $\times$
        & 70.08 & 66.97 & 59.35
        & 90.96 & 62.34
        & 69.94 \\

        Global-only
        & $\checkmark$ & $\times$ & $\checkmark$
        & 69.52 & 66.57 & 58.18
        & 90.50 & 62.03
        & 69.36 \\

        \midrule

\rowcolor{cyan!12}
Full model
& $\checkmark$ & $\checkmark$ & $\checkmark$
        & 70.74 & 68.14 & \textbf{60.28}
        & 91.71 & 64.55
        & 71.08 \\

        \bottomrule
    \end{tabular}
    }
\end{table}

\begin{figure}[t]
    \centering
    \includegraphics[width=\linewidth]{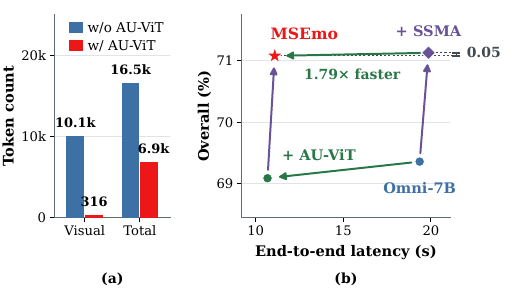}
    \caption{
\textbf{AU-ViT efficiency.}
(a) Visual and total input token counts with SSMA enabled.
(b) Overall score versus end-to-end inference latency for four configurations.
Latency is measured on prefixes containing at least 31 segments.
}
    \label{fig:efficiency}
\end{figure}

\paragraph{AU-ViT efficiency.}
Figure~\ref{fig:efficiency} presents the token compression and performance-efficiency trade-off of AU-ViT.
With SSMA enabled, AU-ViT reduces the number of visual tokens from 10,112 to 316, achieving \(32\times\) compression, and decreases the average total input length from 16,547 to 6,875 tokens.
End-to-end inference latency decreases from 19.86\,s to 11.09\,s, yielding a \(1.79\times\) speedup, while the overall score on the full test set decreases by only 0.05 points.
These results show that AU-ViT improves inference efficiency while largely preserving task performance.

\paragraph{Input setting analysis.}
Table~\ref{tab:history_ablation} compares input settings for MSEmo.
Using only the current segment achieves comparable performance to full history on T1, possibly because facial expressions and vocal cues in the current segment provide sufficient information for emotion recognition.
In contrast, full history improves T4 and T5 by 9.52 and 10.29 points, respectively, suggesting that explaining emotion changes and predicting responses benefit from preceding interactions.
The streaming setting uses history up to the observation cutoff, while full video includes subsequent segments.
Full history outperforms full video on T1, T2, T3, and T4, suggesting that future content does not necessarily improve understanding at the cutoff.
Shuffling history reduces performance on all three evaluated tasks, showing that segment order affects the model's results.

\begin{table}[t]
    \centering
    \caption{
\textbf{Effect of input setting.}
A dash indicates that the task is not evaluated under the corresponding setting.
}
    \label{tab:history_ablation}

    \setlength{\tabcolsep}{5pt}
    \begin{tabular}{lccccc}
        \toprule
        \textbf{Input context} & \textbf{T1} & \textbf{T2}
        & \textbf{T3} & \textbf{T4} & \textbf{T5} \\
        \midrule
        Current only
        & \textbf{70.84} & -- & -- & 82.19 & 54.26 \\
        Shuffled history
        & 65.18 & -- & -- & 79.75 & 47.22 \\
        Full video
        & 70.52 & 67.42 & 59.70 & 90.94 & -- \\
        \rowcolor{cyan!12}
        Full history (Ours)
        & 70.74 & \textbf{68.14} & \textbf{60.28}
        & \textbf{91.71} & \textbf{64.55} \\
        \bottomrule
    \end{tabular}
\end{table}

\paragraph{Additional analyses.}
We compare LLM judges against human ratings and select the one with the highest agreement (Appendix~F).
Representative model responses and additional experiments, including modality ablation, are presented in Appendices~G and~H, respectively.

\section{Conclusion}
\label{sec:conclusion}

We introduce StreamEmo, a dataset and benchmark for multimodal streaming emotion understanding across five task categories.
We propose MSEmo, which combines AU-ViT for visual compression with SSMA for speaker-state modeling and history retrieval.
Experiments show that MSEmo achieves state-of-the-art (SOTA) overall performance on StreamEmo, while AU-ViT reduces visual tokens and accelerates end-to-end inference.

\section*{LLM Usage Statement}

We used Qwen3.6-35B-A3B-FP8 and SALMONN for dataset annotation and Qwen3.6-35B-A3B-FP8 for evaluation, as described in the main paper. MSEmo uses Qwen2.5-Omni as its backbone. OpenAI Codex was used to polish sentences, review code, assist with figure layout design, discuss the feasibility of research ideas, and analyze the strengths of the experimental results. The authors are responsible for reviewing the generated content and the final submission.

{
    \small
    \bibliographystyle{ieeenat_fullname}
    \bibliography{main}
}

\clearpage\twocolumn[
    \begin{center}
        {\Large\bfseries
        StreamEmo: A Benchmark for Multimodal Streaming Emotion Understanding
        \par}

        \vspace{0.5em}

        {\Large Supplementary Material\par}
    \end{center}

    \vspace{1em}
]

\appendix

\section{Dataset Processing}

\subsection{Source Datasets}

StreamEmo is built upon six existing multimodal emotion datasets.
These datasets cover English and Chinese and include individual expression, dyadic dialogue, and multiparty interaction.

\noindent\textbf{IEMOCAP.}
IEMOCAP~\cite{iemocap} is a multimodal emotion dataset containing scripted and improvised dyadic interactions performed by ten actors across five sessions.
It provides approximately 12 hours of audiovisual recordings, together with transcriptions and categorical and dimensional emotion annotations.

\noindent\textbf{MELD.}
MELD~\cite{meld} is a multimodal emotion recognition dataset collected from the television series \textit{Friends}.
It contains approximately 13,000 utterances from 1,433 dialogues, including interactions with multiple speakers.
Each utterance is associated with text, audio, and visual information and is annotated with emotion and sentiment labels.

\noindent\textbf{CMU-MOSI.}
CMU-MOSI~\cite{mosi} is a multimodal sentiment analysis dataset collected from online opinion videos.
It contains individual speakers expressing opinions and provides textual, acoustic, and visual information.
The opinion segments are annotated for sentiment intensity and subjectivity.

\noindent\textbf{CMU-MOSEI.}
CMU-MOSEI~\cite{mosei} is a multimodal dataset for sentiment and emotion analysis collected from online videos.
It covers a diverse range of speakers and topics and provides textual, acoustic, and visual information.
The video segments are annotated with sentiment intensity and emotion labels.

\noindent\textbf{MultiDialog.}
MultiDialog~\cite{multidialog} is a multimodal spoken dialogue dataset containing approximately 9,000 dialogues and 340 hours of audiovisual recordings.
The conversations are performed by pairs of speakers according to scripts based on TopicalChat and include emotion annotations.

\noindent\textbf{EmotionTalk.}
EmotionTalk~\cite{emotiontalk} is a Chinese multimodal emotion dataset containing dyadic conversations across diverse scenarios.
It comprises 23.6 hours of speech from 19 actors.
The dataset provides emotion categories, sentiment labels, and descriptions of emotional speaking styles.

\subsection{Data Preprocessing}

\begin{figure}[t]
    \centering
    \includegraphics[width=\columnwidth]{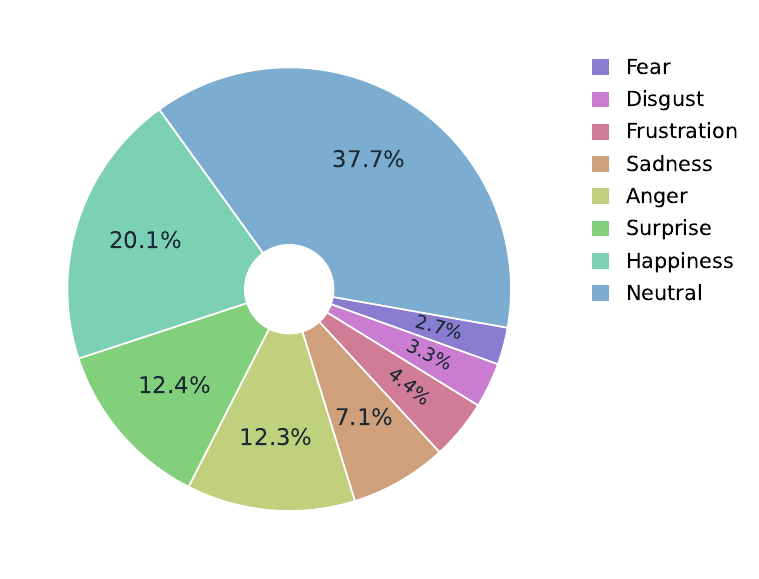}
    \caption{
    \textbf{Emotion label distribution.}
    }
    \label{fig:label_distribution}
\end{figure}

For each source dataset, we group segments by their original dialogue or video and arrange them in chronological order using the available timing information.
Each segment corresponds to one utterance by a speaker and contains one or more sentences.
We retain the transcript, speaker, timestamps, and available audio and visual information for each segment.
We also use the emotion and sentiment labels provided by the source datasets.
For visualization, the applicable emotion labels are grouped into eight categories, as shown in Fig.~\ref{fig:label_distribution}.

For visual processing, we detect faces in the video frames and associate them with the corresponding speakers.
The prepared text, audio, facial frames, and available video clips are used in subsequent annotation and model evaluation.

\subsection{Data Splits}

We divide StreamEmo into training, validation, and test sets.
All question-answer pairs from the same dialogue or video are assigned to the same split, ensuring that their shared interaction history does not appear across splits.

For IEMOCAP, we use Sessions 1 to 4 for training and divide the dialogues in Session 5 between the validation and test sets.
For the other datasets, we retain their original splits.

The resulting training, validation, and test sets contain 106,231, 15,581, and 10,018 question-answer pairs, respectively.

\begin{figure*}[t]
    \centering
    \includegraphics[width=\textwidth]{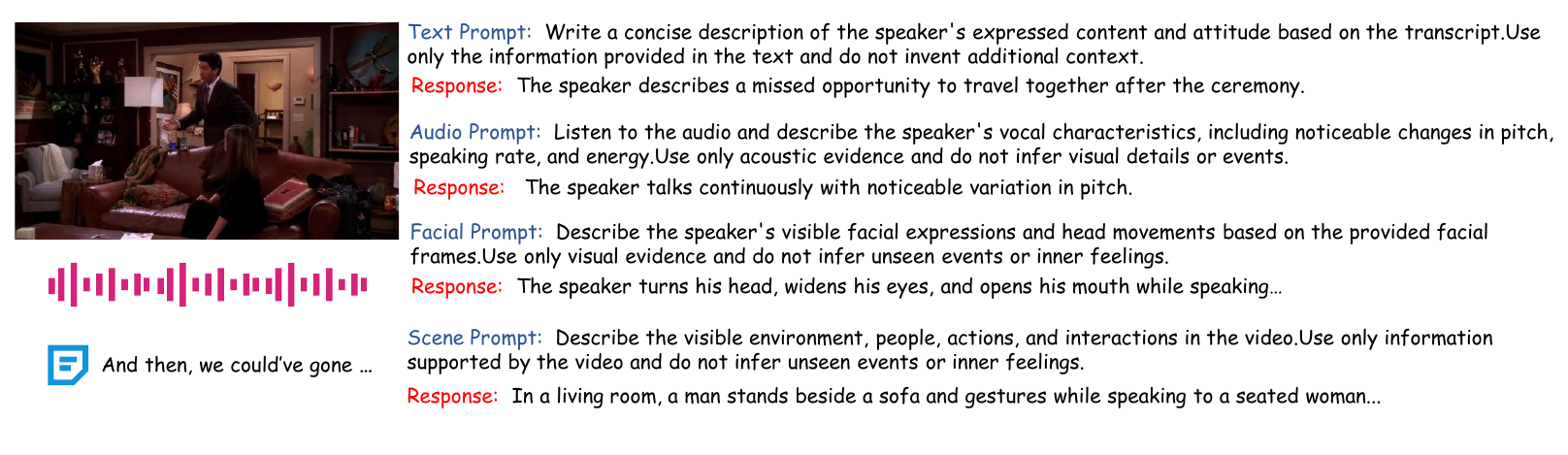}
    \caption{
\textbf{Examples of multimodal annotation prompts and responses.}
}
    \label{fig:annotation_prompts}
\end{figure*}

\section{Annotation and Quality Assessment}

We provide additional details of the annotation and quality assessment process used to construct StreamEmo.
We describe the generation of multimodal descriptions, historical context and event relations, followed by automatic checks and human evaluation.

\subsection{Data Annotation}

For each segment, we generate textual, acoustic, facial, and scene descriptions from the available information.
We use Qwen3.6-35B-A3B-FP8~\cite{qwen36} to generate textual, facial, and scene descriptions.
The textual description summarizes the speaker's expressed content and attitude based on the transcript.
For acoustic annotation, we provide the segment audio and a prompt to SALMONN~\cite{salmonn} to generate a description of the speaker's vocal characteristics.
For facial annotation, we detect faces using YuNet~\cite{yunet}, associate them with the corresponding speakers, and generate descriptions from the extracted facial frames.
We also generate scene descriptions from available video clips to capture the environment, actions, and interactions.
Examples of prompts and responses are shown in Fig.~\ref{fig:annotation_prompts}.

We also summarize the preceding dialogue and infer the communicative intent of the current utterance from its transcript and the dialogue history.
The summary preserves key information from earlier interactions, while the intent describes the immediate function of the utterance, such as asking for clarification or rejecting a suggestion.
These annotations provide context for event relation annotation and question-answer construction.

\subsection{Event Relation Construction}

For each current event, we construct a candidate set from its preceding events. We retain the two most recent available events and use Qwen to assess the relevance of earlier events. Earlier events judged relevant are ranked using scores derived from the probabilities of the candidate tokens 0 and 1. We select up to six of the highest-ranked events and combine them with the two most recent events. The candidates are then arranged in chronological order.

Given the current event, we provide the model with the candidate set constructed above and the available annotations of its events. The model determines whether any candidate events are related to the current event. If so, it selects one to three events from the set and generates a description of their relationship with the current event. The selected historical events and the current event are connected by a hyperedge associated with the generated relation description. If none of the candidates provides sufficient evidence, no event is selected and no hyperedge is created.

\subsection{Quality Checks}

For communicative intent, we check the generated description against the current transcript and preceding dialogue.
The description should reflect the immediate function of the utterance and should not introduce unsupported motives, causes, or future consequences.
Descriptions that do not meet these requirements are revised or rejected.

For event relations, we check whether the selected events occur before the current event and whether the relation description is supported by the selected events.
We also verify event identities and the availability of the evidence used.
Relations with incorrect event references or unsupported descriptions are revised or rejected.

For future response prediction, we check whether the observed history provides a reasonable basis for the reference emotion or subsequent behavior.
For responder prediction, we check whether the reference speaker matches the actual next speaker and whether that speaker provides a clear response in the subsequent interaction.

\subsection{Human Assessment}

To assess the quality of the automatically constructed question-answer pairs, we randomly sample 1,000 pairs using stratified sampling across task categories and data sources.

Three trained bilingual evaluators independently assess each pair. They examine whether the question is clear and unambiguous, whether it is reasonable given the observed interaction history, and whether the reference answer is correct. Each evaluator makes a binary judgment of whether the pair is acceptable. A pair is considered valid if at least two evaluators judge it to be acceptable.

As shown in Table~\ref{tab:human_quality_breakdown}, 917 of the 1,000 sampled pairs are considered valid, resulting in an overall approval rate of 91.7\%. To measure agreement among the evaluators, we compute Fleiss' Kappa~\cite{fleiss1971} from their independent judgments and obtain a score of 0.78.

\begin{table}[t]
    \centering
    \caption{
    \textbf{Human quality assessment.}
    }
    \label{tab:human_quality_breakdown}
    \setlength{\tabcolsep}{5pt}
    \begin{tabular}{lccc}
        \toprule
        \textbf{Task} & \textbf{Sampled} & \textbf{Approved} & \textbf{Rate} \\
        \midrule
        T1: Recognition & 340 & 318 & 93.5\% \\
        T2: Transition & 242 & 222 & 91.7\% \\
        T3: Trajectory & 132 & 119 & 90.2\% \\
        T4: Cause & 93 & 83 & 89.2\% \\
        T5: Prediction & 193 & 175 & 90.7\% \\
        \midrule
        \textbf{Overall} & \textbf{1,000} & \textbf{917} & \textbf{91.7\%} \\
        \bottomrule
    \end{tabular}
\end{table}

\section{LLM Judge Scoring}
\label{sec:judge_scoring}

We use Qwen3.6-35B-A3B-FP8 as the LLM judge for cause explanation and future behavior prediction.
The judge assigns each response a score from 0 to 3 according to the criteria in Table~\ref{tab:judge_scoring}.

For cause explanation, the judge evaluates the model's explanation using the question, observed dialogue history, and reference answer.
For behavior prediction, the judge compares the model's prediction with the reference answer.

For each task, we divide the scores by 3 and average them across samples.

\begin{table}[t]
    \centering
    \caption{
    \textbf{LLM judge scoring criteria.}
    }
    \label{tab:judge_scoring}
    \small
    \setlength{\tabcolsep}{4pt}
    \begin{tabular}{
        >{\centering\arraybackslash}m{0.08\columnwidth}
        >{\raggedright\arraybackslash}m{0.37\columnwidth}
        >{\raggedright\arraybackslash}m{0.37\columnwidth}
    }
        \toprule
        \textbf{Score} & \textbf{Cause Explanation} & \textbf{Behavior Prediction} \\
        \midrule
        3 & Identifies the key cause and its connection to the emotion change. & Correctly predicts the core behavior. \\
        2 & Identifies a relevant cause, but misses or inaccurately describes a key detail or connection. & Predicts a related behavior, but misses or inaccurately describes an important detail. \\
        1 & Provides relevant background or restates the emotion without identifying a concrete cause. & Provides a vague or topic-related prediction without a concrete behavior. \\
        0 & Gives an incorrect, unsupported, or irrelevant cause, or no answer. & Gives an incorrect, contradictory, or irrelevant prediction, or no answer. \\
        \bottomrule
    \end{tabular}
\end{table}

\section{AU Definitions and Training Details}

\subsection{AU Definitions}

AU-ViT uses 17 facial action units (AUs) to represent facial movements.
The corresponding AU indices and action names are listed in Table~\ref{tab:au_definitions}.

\begin{table}[t]
    \centering
    \caption{\textbf{Facial action units used in AU-ViT.}}
    \label{tab:au_definitions}
    \small
    \setlength{\tabcolsep}{4pt}
    \begin{tabular}{clcl}
        \toprule
        \textbf{AU} & \textbf{Facial Action} &
        \textbf{AU} & \textbf{Facial Action} \\
        \midrule
        AU01 & Inner brow raiser & AU14 & Dimpler \\
        AU02 & Outer brow raiser & AU15 & Lip corner depressor \\
        AU04 & Brow lowerer & AU17 & Chin raiser \\
        AU05 & Upper lid raiser & AU20 & Lip stretcher \\
        AU06 & Cheek raiser & AU23 & Lip tightener \\
        AU07 & Lid tightener & AU25 & Lips part \\
        AU09 & Nose wrinkler & AU26 & Jaw drop \\
        AU10 & Upper lip raiser & AU45 & Blink \\
        AU12 & Lip corner puller & & \\
        \bottomrule
    \end{tabular}
\end{table}

\subsection{AU-ViT Training}

We use OpenFace~\cite{openface} to estimate the intensities of the 17 AUs for the facial frames extracted from StreamEmo segments. The estimated intensities are normalized from the range of 0 to 5 to the range of 0 to 1 and used as pseudo-labels. Frames with unsuccessful detection or an OpenFace confidence below 0.70 are excluded from AU supervision. We train the AU estimator on facial frames from the StreamEmo training split using a masked Smooth L1 loss over valid AU predictions.

After each training epoch, we evaluate the predicted AU intensities against the OpenFace pseudo-labels on facial frames from the StreamEmo validation split using mean absolute error (MAE). The checkpoint with the lowest validation MAE is selected.

\section{Implementation Details}
\label{app:baselines}

We fine-tune MSEmo and the baseline models using LoRA for one epoch. The LoRA rank, scaling factor, and dropout rate are 64, 128, and 0.05, respectively. We use a learning rate of \(1\times10^{-5}\) and an effective batch size of 16.

Many emotion-specialized models are designed to process a single video clip and do not directly support a sequence of video segments from a dialogue. In addition, some models have limited context lengths and cannot accommodate the visual tokens from long video histories. We therefore select AffectGPT as the emotion-specialized baseline.

\begin{figure*}[t]
    \centering
    \includegraphics[width=\textwidth]{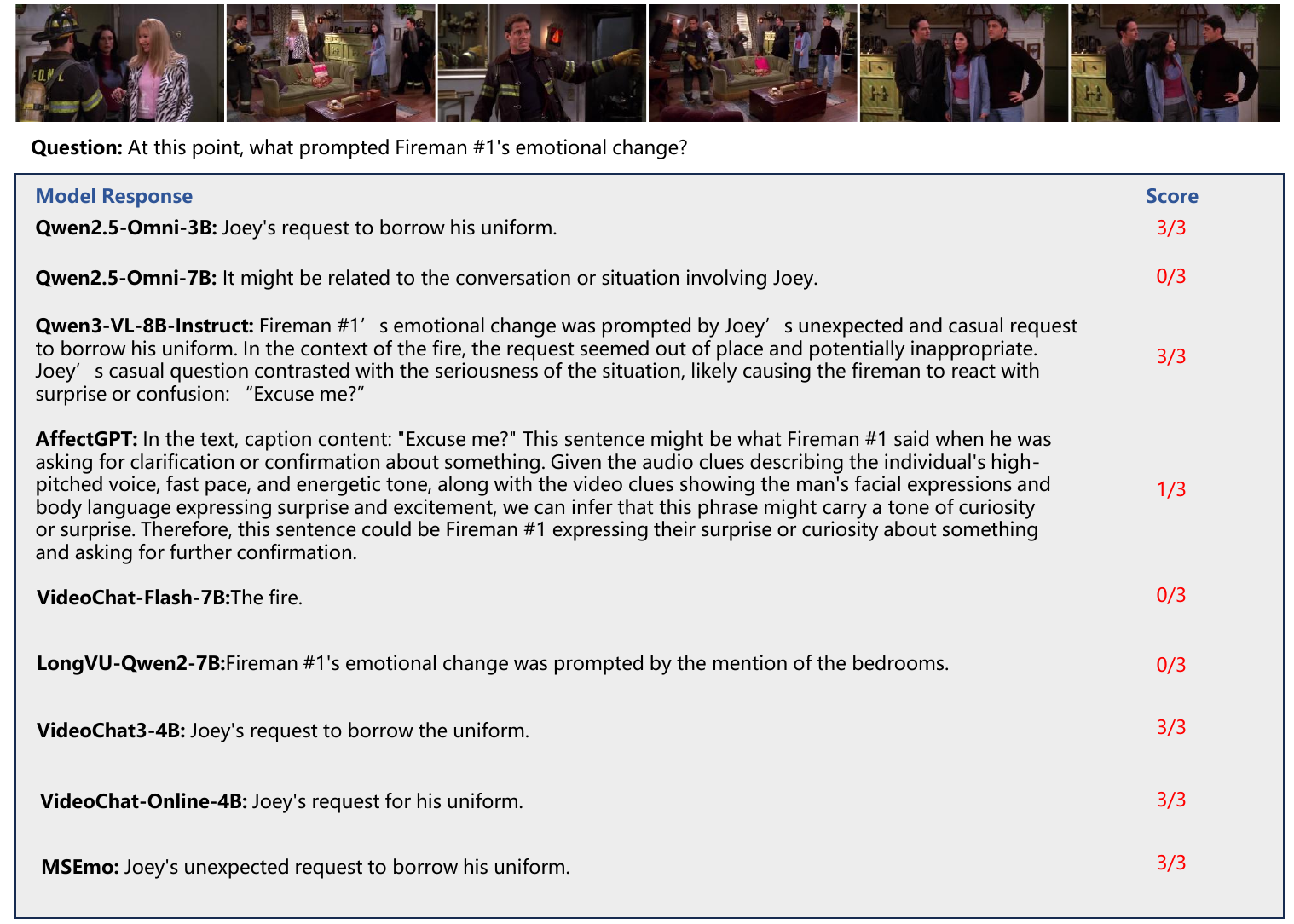}
    \caption{\textbf{Visualization of model responses.}}
    \label{fig:qualitative_example}
\end{figure*}

\section{LLM Judge Evaluation}
\label{app:judge}

To evaluate the reliability of LLM-based scoring, we sample 100 model responses from cause explanation and 100 from future behavior prediction. Three human evaluators independently score each response from 0 to 3 using the corresponding task-specific criteria. For each response, we use the median of the three human scores as the reference score.

We compare four LLM judges on the same responses using the same scoring criteria. For each task, we measure agreement with human ratings using quadratic-weighted Cohen's \(\kappa\) and Spearman's rank correlation \(\rho\). The results are shown in Table~\ref{tab:judge_comparison}.

\begin{table}[t]
    \centering
    \caption{\textbf{Comparison of LLM judges with human ratings.} Cause and Behavior denote cause explanation and future behavior prediction, respectively. \(\kappa\) and \(\rho\) denote quadratic-weighted Cohen's kappa and Spearman's rank correlation.}
    \label{tab:judge_comparison}

    \setlength{\tabcolsep}{5pt}
    \resizebox{\columnwidth}{!}{
    \begin{tabular}{lccccc}
        \toprule
        \multirow{2}{*}{\textbf{LLM Judge}}
        & \multirow{2}{*}{\textbf{Type}}
        & \multicolumn{2}{c}{\textbf{Cause}}
        & \multicolumn{2}{c}{\textbf{Behavior}} \\
        \cmidrule(lr){3-4}
        \cmidrule(lr){5-6}
        & & \(\boldsymbol{\kappa}\uparrow\) & \(\boldsymbol{\rho}\uparrow\)
        & \(\boldsymbol{\kappa}\uparrow\) & \(\boldsymbol{\rho}\uparrow\) \\
        \midrule
        GPT-OSS-20B & Open & 0.75 & 0.79 & 0.70 & 0.74 \\
        GLM-4.7-Flash & Open & 0.71 & 0.76 & 0.72 & 0.75 \\
        \rowcolor{cyan!12}
        Qwen3.6-35B-A3B-FP8 & Open & 0.78 & 0.82 & \textbf{0.77} & 0.81 \\
        Claude Sonnet 4.5 & Closed & \textbf{0.81} & \textbf{0.84} & 0.76 & \textbf{0.82} \\
        \bottomrule
    \end{tabular}
    }
\end{table}

Claude Sonnet 4.5 achieves a slightly higher average \(\kappa\) across the two tasks (0.785) than Qwen3.6-35B-A3B-FP8 (0.775). Qwen also achieves the highest average \(\kappa\) among the evaluated open-weight models. Considering its comparable agreement and evaluation cost, we use Qwen3.6-35B-A3B-FP8 as the judge for StreamEmo.

\paragraph{Ranking under different judges.}

We further examine whether model comparisons change with the choice of LLM judge. We select MSEmo and three representative baselines: the general-purpose model Qwen3-VL-8B~\cite{qwen3vl}, the streaming video model VideoChat3-4B~\cite{videochat3}, and the emotion-specialized model AffectGPT~\cite{affectgpt}. Qwen3.6 and Claude Sonnet 4.5 score the same model responses for cause explanation and behavior prediction.

As shown in Table~\ref{tab:judge_ranking}, the four models retain the same ranking under both judges on each task. MSEmo also achieves the highest average score across the two tasks under both judges. These results indicate that the ranking of the evaluated models remains consistent when changing the judge in this comparison.

\begin{table}[t]
    \centering
    \caption{
    \textbf{Model scores under different LLM judges.}
    Qwen and Claude denote Qwen3.6 and Claude Sonnet 4.5, respectively.
    Avg is the average of the cause explanation and behavior prediction scores.
    }
    \label{tab:judge_ranking}

    \setlength{\tabcolsep}{3pt}
    \resizebox{\columnwidth}{!}{
    \begin{tabular}{lcccccc}
        \toprule
        \multirow{2}{*}{\textbf{Model}}
        & \multicolumn{2}{c}{\textbf{Cause}}
        & \multicolumn{2}{c}{\textbf{Behavior}}
        & \multicolumn{2}{c}{\textbf{Avg}} \\
        \cmidrule(lr){2-3}
        \cmidrule(lr){4-5}
        \cmidrule(lr){6-7}
        & \textbf{Qwen} & \textbf{Claude}
        & \textbf{Qwen} & \textbf{Claude}
        & \textbf{Qwen} & \textbf{Claude} \\
        \midrule

        Qwen3-VL-8B
        & \textbf{91.95} & \textbf{90.38}
        & 51.80 & 50.18
        & 71.88 & 70.28 \\

        VideoChat3-4B
        & 88.93 & 86.45
        & 51.02 & 48.72
        & 69.98 & 67.59 \\

        AffectGPT
        & 73.21 & 70.62
        & 41.70 & 39.35
        & 57.46 & 54.99 \\

        \midrule

        \rowcolor{cyan!12}
        MSEmo (Ours)
        & 91.71 & 90.15
        & \textbf{57.35} & \textbf{55.64}
        & \textbf{74.53} & \textbf{72.90} \\

        \bottomrule
    \end{tabular}
    }
\end{table}

\section{Qualitative Examples}
\label{app:examples}

Figure~\ref{fig:qualitative_example} presents an example of model responses to a cause explanation question in StreamEmo. Several models identify Joey's request to borrow the firefighter's uniform, while others attribute the emotional change to the fire or the mention of the bedrooms. This example illustrates differences in how models identify relevant events from the observed interaction.

\section{Additional Experiments}
\label{app:additional}

\subsection{Modality Ablation}
\label{app:modality_ablation}
Table~\ref{tab:modality_ablation} presents the performance of MSEmo with different input modalities. All bimodal combinations outperform the unimodal settings, indicating that the modalities provide complementary information. Among the bimodal settings, text and visual inputs achieve the highest overall score of 70.46. Adding audio further improves the score to 71.08.

\begin{table}[t]
    \centering
    \caption{\textbf{Input modality ablation.} A, V, and T denote audio, cropped-face visual inputs, and dialogue subtitles, respectively.}
    \label{tab:modality_ablation}
    \setlength{\tabcolsep}{10pt}
    \begin{tabular}{cccc}
        \toprule
        \textbf{A} & \textbf{V} & \textbf{T} & \textbf{Overall} \(\uparrow\) \\
        \midrule
        \(\times\) & \(\times\) & \(\checkmark\) & 62.67 \\
        \(\checkmark\) & \(\times\) & \(\times\) & 66.06 \\
        \(\times\) & \(\checkmark\) & \(\times\) & 66.16 \\
        \midrule
        \(\checkmark\) & \(\times\) & \(\checkmark\) & 69.37 \\
        \(\checkmark\) & \(\checkmark\) & \(\times\) & 70.24 \\
        \(\times\) & \(\checkmark\) & \(\checkmark\) & 70.46 \\
        \midrule
        \rowcolor{cyan!12}
        \(\checkmark\) & \(\checkmark\) & \(\checkmark\) & \textbf{71.08} \\
        \bottomrule
    \end{tabular}
\end{table}

\subsection{Performance across History Lengths}
\label{app:history_length}

\begin{figure}[t]
    \centering
    \includegraphics[width=\columnwidth]{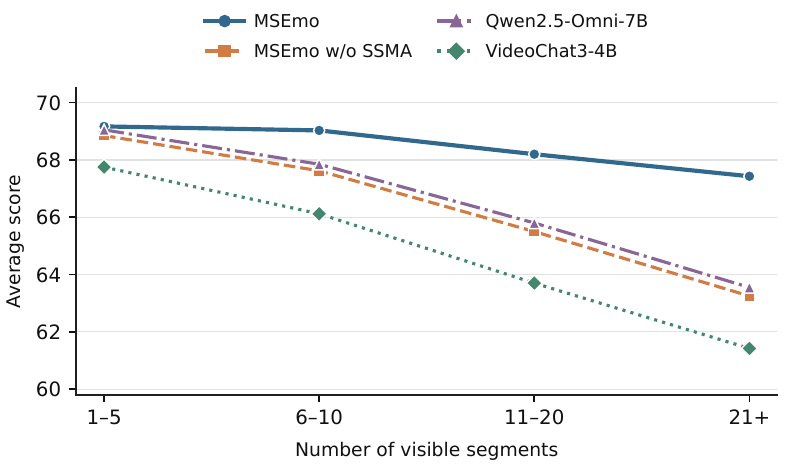}
    \caption{
    \textbf{Model performance across history lengths.}
    }
    \label{fig:history_length}
\end{figure}

We group test questions into four ranges according to the number of visible segments and compare model performance in Fig.~\ref{fig:history_length}. Since responder prediction has few samples in some groups, we exclude it from T5 for this analysis. T5 is computed as the average of emotion and behavior prediction scores, and the overall score is the average of the five task scores.

As history length increases, the scores of all models decrease, while MSEmo shows the smallest decline. Its score drops by 1.74 points from the shortest to the longest history group, compared with 5.60 points for the model without SSMA. In the longest-history group, MSEmo outperforms the model without SSMA and Qwen2.5-Omni-7B by 4.18 and 3.88 points, respectively. These results suggest that SSMA helps MSEmo maintain performance across longer interaction histories.

\subsection{History Retrieval Ablation}
\label{app:history_retrieval}

To further examine the contribution of state modeling, we add a history attention baseline to the component ablation in the main paper. This baseline directly retrieves information from historical segment representations using attention, without maintaining speaker-specific or global dialogue states. As shown in Table~\ref{tab:history_retrieval}, history attention slightly improves the overall score over the model without SSMA. The full model further outperforms history attention by 1.80 points, with a particularly large improvement on future response prediction (T5). These results suggest that both retrieving historical information and modeling speaker and dialogue states can benefit streaming emotion understanding.

\begin{table}[t]
    \centering
    \caption{
    \textbf{Comparison with history attention.}
    }
    \label{tab:history_retrieval}

    \setlength{\tabcolsep}{4pt}
    \resizebox{\columnwidth}{!}{
    \begin{tabular}{lcccccc}
        \toprule
        \textbf{Configuration}
        & \textbf{T1}
        & \textbf{T2}
        & \textbf{T3}
        & \textbf{T4}
        & \textbf{T5}
        & \textbf{Overall} \\
        \midrule

        w/o SSMA
        & 69.19 & 66.97 & 58.71 & 89.84 & 60.73 & 69.09 \\

        History attention
        & 69.42 & 67.14 & 58.87 & 90.41 & 60.56 & 69.28 \\

        Speaker-only
        & 70.08 & 66.97 & 59.35 & 90.96 & 62.34 & 69.94 \\

        Global-only
        & 69.52 & 66.57 & 58.18 & 90.50 & 62.03 & 69.36 \\

        \midrule

        \rowcolor{cyan!12}
        Full MSEmo
        & \textbf{70.74} & \textbf{68.14} & \textbf{60.28}
        & \textbf{91.71} & \textbf{64.55} & \textbf{71.08} \\

        \bottomrule
    \end{tabular}
    }
\end{table}

\subsection{Visual Compression Comparison}
\label{app:visual_compression}

Table~\ref{tab:visual_compression} compares AU-ViT with two visual compression baselines. Average Pooling averages the spatial patch features of each frame. Generic Queries retains the I/P-frame processing of AU-ViT but uses learnable queries without AU supervision. Both baselines produce eight visual tokens per segment.

AU-ViT outperforms Average Pooling by 1.06 points, suggesting that its visual representation is more effective than simple spatial pooling at the same token budget. It also outperforms Generic Queries by 0.52 points, indicating that AU supervision helps learn facial representations for emotion understanding. Compared with the setting without AU-ViT, the overall score decreases by only 0.05 points.

\begin{table}[t]
    \centering
    \caption{
    \textbf{Comparison of visual compression methods.}
    All configurations use SSMA.
    }
    \label{tab:visual_compression}

    \setlength{\tabcolsep}{4pt}
    \resizebox{\columnwidth}{!}{
    \begin{tabular}{lcccccc}
        \toprule
        \textbf{Method}
        & \textbf{T1}
        & \textbf{T2}
        & \textbf{T3}
        & \textbf{T4}
        & \textbf{T5}
        & \textbf{Overall} \\
        \midrule

        w/o AU-ViT
        & \textbf{70.80} & \textbf{68.15} & 59.69
        & \textbf{91.73} & \textbf{65.29} & \textbf{71.13} \\

        Average Pooling
        & 69.63 & 67.12 & 59.18
        & 91.38 & 62.79 & 70.02 \\

        Generic Queries
        & 70.21 & 67.53 & 59.72
        & 91.56 & 63.78 & 70.56 \\

        \midrule

        \rowcolor{cyan!12}
        AU-ViT (Ours)
        & 70.74 & 68.14 & \textbf{60.28}
        & 91.71 & 64.55 & 71.08 \\

        \bottomrule
    \end{tabular}
    }
\end{table}
\end{document}